\documentclass[sigconf]{acmart}

\usepackage{booktabs}
\usepackage{array}
\usepackage{makecell}
\usepackage{multirow}
\usepackage{subcaption}

\acmConference{}{}{}
\renewcommand\footnotetextcopyrightpermission[1]{}
\setcopyright{none}
\newcommand{\cnnlstm}{CNN--LSTM}
\newcommand{\mplstm}{MediaPipe--LSTM}
\newcommand{\sign}[1]{\textit{#1}}

\begin{document}

\title{RGB vs. Landmark Based Deep Learning for Word Level ASL Recognition}

\author{KaiJun He}
\email{khe11@jh.edu}
\orcid{0009-0007-8220-0442}
\affiliation{%
  \institution{Johns Hopkins University}
  \city{Baltimore}
  \state{Maryland}
  \country{USA}
}

\author{Yaw Ofori-Addae}
\email{yoforia1@jh.edu}
\affiliation{%
  \institution{Johns Hopkins University}
  \city{Baltimore}
  \state{Maryland}
  \country{USA}
}

\author{Emma Park}
\email{opark6@jhmi.edu}
\affiliation{%
  \institution{Johns Hopkins University}
  \city{Baltimore}
  \state{Maryland}
  \country{USA}
}

\author{Shi Ming Chung}
\email{schung72@jhu.edu}
\affiliation{%
  \institution{Johns Hopkins University}
  \city{Baltimore}
  \state{Maryland}
  \country{USA}
}

\author{Alhassan S. Yasin}
\email{ayasin1@jhu.edu}
\orcid{0009-0001-8033-9850}
\affiliation{%
  \institution{Johns Hopkins University}
  \city{Baltimore}
  \state{Maryland}
  \country{USA}
}

\begin{abstract}
Word-level sign language recognition from video is a prerequisite for practical sign-to-text tools, yet it remains difficult because signs are dynamic, signer-dependent, and recorded under highly variable conditions. We investigate word-level American Sign Language (ASL) recognition from short clips of the MS-ASL dataset using two deep-learning pipelines that differ in their input representation: an appearance-based \cnnlstm{} that couples a pretrained ResNet-18 frame encoder with a recurrent temporal model over raw RGB frames, and a landmark-based \mplstm{} that first extracts 21 three-dimensional keypoints per hand with the MediaPipe Hand Landmarker and then models the resulting 126-dimensional trajectories with an LSTM. Both pipelines operate on fixed-length sequences of 32 uniformly sampled frames and are evaluated first on five and then on ten ASL classes. In the five-class setting, the \cnnlstm{} reached 85.71\% test accuracy and the \mplstm{} 94.6\%; in the ten-class setting, the \cnnlstm{} reached 60.27\% and the \mplstm{} 73.5\% (72.5\% balanced accuracy). Three \cnnlstm{} ablations---attention pooling, layer normalization with partial fine-tuning, and a capacity-matched recurrent model---did not consistently improve on the baseline. In a webcam prototype, MediaPipe feature extraction required roughly 30--40\,ms per frame versus 70--80\,ms or more for the CNN encoder, although both systems streamed at a similar 7--8 frames per second. The results expose a trade-off between the richer visual context retained by RGB features and the compactness and interpretability of landmark features. Because the two pipelines applied different clip-level quality filters and were therefore evaluated on different test sets, the accuracy gap should be read as indicative rather than as a controlled comparison.
\end{abstract}


\maketitle
\pagestyle{plain}

% ==================================================================
\section{Introduction}
\label{sec:introduction}

\subsection{Background and Motivation}
American Sign Language (ASL) is the primary language of many members of the Deaf and Hard of Hearing community in the United States. Everyday communication between signers and non-signers nevertheless remains difficult, largely because practical tools that recognize ASL from ordinary video and render it as text in real time are still scarce. Automatic sign language recognition has therefore attracted sustained interest in computer vision and machine learning, with surveyed approaches ranging from handcrafted spatio-temporal descriptors to end-to-end deep networks \cite{rastgoo2021survey}.

Despite substantial progress in deep learning, deployed systems remain narrow in scope. Many recognize only the static fingerspelling alphabet, which reduces the task to single-image classification and ignores the motion that carries most lexical information in ASL. Systems that do target full signed words often depend on datasets with pre-extracted features or controlled recording conditions, which do not reflect the variability of raw video captured by consumer cameras \cite{rastgoo2021survey,vaezi2019msasl}. Bridging this gap requires pipelines that start from unconstrained video and end with a word-level prediction.

\subsection{Problem Statement and Objectives}
We address \emph{isolated} (word-level) ASL recognition: given a short video clip containing a single sign, the system must assign it to one of $K$ ASL word classes. Rather than designing a model from scratch, we build on open-source components and compare two representations that dominate current practice in video-based sign recognition:
\begin{enumerate}
    \item \textbf{Approach~1 (\cnnlstm):} an appearance-based model that learns directly from RGB frames, using a pretrained ResNet-18 \cite{he2016resnet} as a per-frame encoder and a Long Short-Term Memory (LSTM) network \cite{hochreiter1997lstm} as the temporal model, in the spirit of long-term recurrent convolutional networks \cite{donahue2015lrcn};
    \item \textbf{Approach~2 (\mplstm):} a landmark-based model that first extracts structured hand keypoints with MediaPipe Hands \cite{zhang2020mediapipe,lugaresi2019mediapipe} and then models their motion over time with an LSTM, following recent real-time landmark-based systems \cite{uddin2025norwegian,bustos2026sign}.
\end{enumerate}
The comparison is designed to expose the trade-offs between the two representations in terms of recognition accuracy, computational cost, interpretability, and robustness to real-world variation. The broader objective is to assess whether either pipeline is a viable foundation for future real-time sign-to-text applications. Both models are examined on a five-class and a ten-class subset of the MS-ASL benchmark \cite{vaezi2019msasl}.

\subsection{Contributions}
This work contributes (i)~an end-to-end preprocessing pipeline that turns MS-ASL metadata into fixed-length 32-frame tensors for both RGB and landmark representations, including clip- and frame-level landmark quality auditing (Section~\ref{sec:preprocessing}); (ii)~a \cnnlstm{} baseline with two-stage transfer learning and three architectural ablations evaluated under identical splits and preprocessing (Sections~\ref{sec:cnnlstm} and~\ref{sec:results_cnn10}); (iii)~a \mplstm{} model that reaches 73.5\% test accuracy on ten MS-ASL classes from hand landmarks alone, with a per-class analysis of where landmark-only input succeeds and fails (Section~\ref{sec:results_mp10}); and (iv)~a webcam-based comparison of feature-extraction latency and end-to-end throughput, together with a discussion of the methodological caveats a fair comparison requires (Sections~\ref{sec:results_summary} and~\ref{sec:discussion}).

\subsection{Related Work}
\label{sec:related}
Early deep-learning approaches to sign recognition applied convolutional neural networks (CNNs) to individual frames or short stacks of frames \cite{pigou2015cnn}, and later work combined CNN frame encoders with recurrent temporal models to recognize dynamic ASL signs from video \cite{bantupalli2018asl}. The general recipe of a pretrained CNN followed by an LSTM was formalized for visual sequence modeling by Donahue et al.\ \cite{donahue2015lrcn}, and it remains a strong and computationally modest baseline for isolated sign recognition. Large-scale benchmarks such as MS-ASL \cite{vaezi2019msasl} and WLASL \cite{li2020wlasl} evaluated such recurrent models alongside three-dimensional convolutional networks, finding that spatio-temporal convolution generally outperforms frame-wise encoders when sufficient data are available, but at considerably higher computational cost.

A complementary line of work replaces raw pixels with structured body or hand keypoints. MediaPipe Hands \cite{zhang2020mediapipe}, built on the MediaPipe framework \cite{lugaresi2019mediapipe}, provides on-device, real-time tracking of 21 landmarks per hand and thereby removes the need for depth sensors or data gloves. Landmark sequences are compact, largely invariant to appearance, and directly interpretable, which has made MediaPipe--LSTM combinations popular for real-time recognition of isolated signs \cite{uddin2025norwegian}. SLRNet is a recent real-time LSTM-based system that follows the same design philosophy \cite{kamble2025slrnet}, and the open-source implementation by Bustos \cite{bustos2026sign}, which combines TensorFlow, MediaPipe, LSTM, and Transformer components, provided a practical starting point for our landmark pipeline. Carneiro et al.\ \cite{carneiro2024sign} showed that low-cost handcrafted spatial and motion descriptors can complement deep features, which motivates the motion-derived features we discuss as future work.

Across this literature, several recurring barriers stand out: limited cleaned and labeled data; the difficulty of capturing fine hand motion from standard RGB video; large variation in lighting, background, skin tone, framing, signer, dialect, and signing style; and heterogeneous clip durations and frame counts \cite{rastgoo2021survey}. MS-ASL addressed the data limitation by manually curating and labeling roughly 25{,}000 clips of 1{,}000 signs from 222 signers \cite{vaezi2019msasl}, and MediaPipe Hands leveraged large-scale real-world and synthetic data during development \cite{zhang2020mediapipe}. Our work builds on both resources while confronting the remaining barriers---particularly clip availability and quality---directly in preprocessing.

% ==================================================================
\section{Methods}
\label{sec:methods}

\subsection{Dataset and Class Selection}
\label{sec:dataset}
All experiments use MS-ASL, a large-scale word-level ASL video dataset \cite{vaezi2019msasl}. MS-ASL does not distribute video files; each sample is instead described by metadata comprising the YouTube video URL, the sign label and its clean text form, a signer identifier, start and end timestamps, the frame range, frame rate, video resolution, and a bounding box around the signing region. Each entry therefore specifies which video to download, which temporal segment to isolate, and the ASL word the segment represents. The official training, validation, and test annotation files are retained as the basis for all splits.

The initial five-class experiments use \sign{book}, \sign{no}, \sign{orange}, \sign{school}, and \sign{teacher}; the ten-class experiments use \sign{book}, \sign{no}, \sign{doctor}, \sign{school}, \sign{teacher}, \sign{happy}, \sign{sit}, \sign{tired}, \sign{learn}, and \sign{deaf}. The ten target classes were selected on the basis of clip availability across the official MS-ASL metadata files, since a substantial fraction of the referenced YouTube videos are no longer accessible; \sign{orange} therefore appears in the five-class subset but not in the ten-class subset, which was reconstituted from the classes with the most usable clips.

\subsection{Preprocessing}
\label{sec:preprocessing}

\subsubsection{Common Temporal Sampling}
Because MS-ASL provides source URLs and signing timestamps rather than prepared video tensors, each source video is downloaded and the annotated signing window is isolated using the start and end timestamps. Frames are then sampled uniformly from that window to produce a fixed-length sequence. This temporal sampling strategy is shared by both approaches, while additional clip-level quality filters differ between the two pipelines. Both approaches were first tested on the five-class subset and then extended to the ten-class subset.

\subsubsection{\cnnlstm{} Preprocessing}
After filtering the official train, validation, and test annotations to the ten target classes and removing entries whose videos could not be downloaded, the final ten-class \cnnlstm{} dataset contained 283 training, 83 validation, and 73 test clips, for a total of 439 usable clips. For each annotated sign segment, the 32 uniformly sampled frames were resized to $224\times224$ pixels, converted to RGB, normalized with ImageNet channel statistics \cite{deng2009imagenet}, and stacked into PyTorch tensors \cite{paszke2019pytorch}. During training, random brightness and contrast perturbations were applied as data augmentation, and a \texttt{WeightedRandomSampler} was used to draw mini-batches with class-balanced frequencies, mitigating the moderate class imbalance visible in Table~\ref{tab:dataset10}.

\subsubsection{\mplstm{} Preprocessing}
For the \mplstm{} approach, a clip is excluded when the source video cannot be downloaded, when its duration falls outside the 0.8–6.0 second range, when the required 32 frames cannot be sampled, or when MediaPipe detects a hand in fewer than 10 of the 32 sampled frames. A separate MediaPipe Hand Landmarker instance is initialized for each clip so that the monotonically increasing timestamps required by MediaPipe's video mode remain valid across clips.

Each sampled frame is processed by the Hand Landmarker \cite{zhang2020mediapipe}, which returns up to 21 landmarks per hand, each with normalized $x$, $y$, and $z$ coordinates. The per-frame feature vector therefore has at most
\begin{equation}
\label{eq:features}
2\ \text{hands} \times 21\ \text{landmarks} \times 3\ \text{coordinates} = 126\ \text{features}.
\end{equation}
Detected hands are assigned to consistent left- and right-hand slots in the feature vector, while undetected hands or frames are zero-filled. Each clip thus becomes a fixed tensor of shape $32\times126$, which is the input to the sequence model described in Section~\ref{sec:mplstm}.

\subsubsection{Landmark Quality Auditing}
\label{sec:quality}
Because MS-ASL provides no ground-truth hand keypoints, the accuracy of individual landmark coordinates cannot be measured directly. Instead, landmark quality is audited at both the clip and the frame level. For each clip, the \emph{detection rate} is defined as
\begin{equation}
\label{eq:detrate}
r = \frac{\#\{\text{sampled frames with at least one detected hand}\}}{32},
\end{equation}
and the pipeline additionally records the numbers of one-hand and two-hand frames. Clips with $r < 10/32 \approx 0.31$ are discarded. Selected frames are also exported with landmark points, indices, and hand connections overlaid on the original image for manual inspection. These checks quantify extraction \emph{coverage} and reveal gross failures, but do not certify coordinate-level accuracy. Per-class detection rates are reported in Table~\ref{tab:dataset10} and Figure~\ref{fig:mp_detection}.

\subsection{Approach 1: \cnnlstm{}}
\label{sec:cnnlstm}

\subsubsection{Architecture}
\begin{figure*}[t]
    \centering
    \begin{subfigure}[t]{0.49\textwidth}
        \centering
        \includegraphics[width=\linewidth]{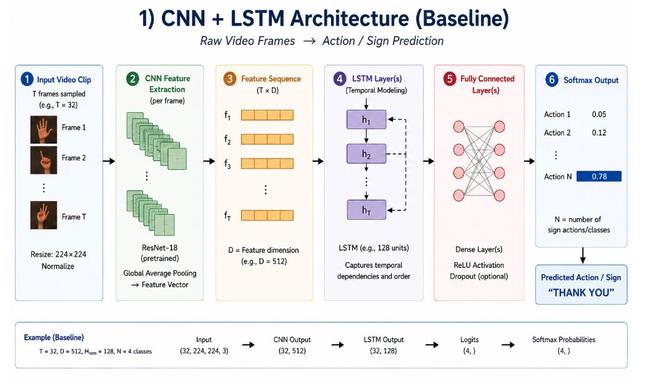}
        \Description{Block diagram of the CNN--LSTM baseline: input video clip, ResNet-18 feature extraction per frame, feature sequence, LSTM temporal modeling, fully connected layer, and softmax output.}
        \caption{Approach~1: \cnnlstm{} baseline.}
        \label{fig:cnn_architecture}
    \end{subfigure}\hfill
    \begin{subfigure}[t]{0.49\textwidth}
        \centering
        \includegraphics[width=\linewidth]{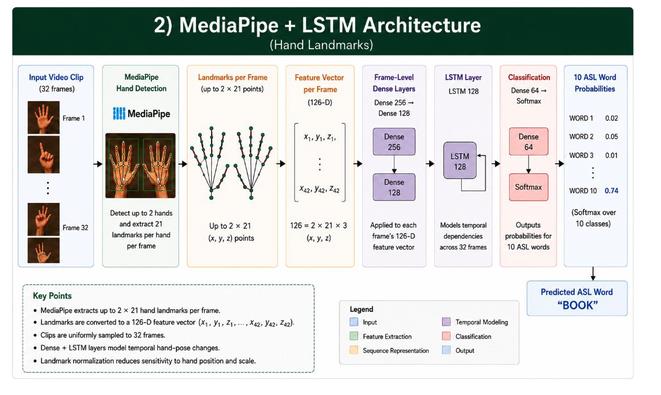}
        \Description{Block diagram of the MediaPipe--LSTM model: input video clip, MediaPipe hand detection, 21 landmarks per hand, 126-dimensional feature vector per frame, dense layers, LSTM layer, dense and softmax classification over ten ASL words.}
        \caption{Approach~2: \mplstm{} model.}
        \label{fig:mediapipe_architecture}
    \end{subfigure}
    \caption{The two recognition pipelines. (a)~Each of the 32 sampled RGB frames is encoded by a pretrained ResNet-18 (classification layer removed) into a $32\times512$ feature sequence, modeled by an LSTM, pooled over time, and classified by a fully connected softmax head; the diagram is schematic, and the implemented baseline uses a 256-unit LSTM, temporal mean pooling, and dropout ($p=0.5$), with 5 or 10 output classes. (b)~MediaPipe Hand Landmarker extracts up to $2\times21$ three-dimensional landmarks per frame (126 features, Equation~\eqref{eq:features}); frame-wise dense layers (256 and 128 units, with layer normalization, ReLU, and dropout) feed a 128-unit LSTM, followed by a 64-unit dense layer and a softmax head. Undetected hands are zero-filled and masked.}
    \label{fig:architectures}
\end{figure*}

The baseline model combines a pretrained ResNet-18 \cite{he2016resnet} with a single-layer LSTM \cite{hochreiter1997lstm} to learn spatial and temporal information jointly, following the recurrent-convolutional design of Donahue et al.\ \cite{donahue2015lrcn}. Figure~\ref{fig:cnn_architecture} sketches the data flow. ResNet-18 was chosen because it offers a favorable balance between accuracy and computational cost while providing transferable ImageNet features \cite{deng2009imagenet}, which matters for a dataset of only a few hundred clips.

Each of the 32 frames is passed independently through ResNet-18 with its final classification layer removed, yielding a 512-dimensional feature vector per frame and hence a $32\times512$ feature sequence per clip. This sequence is processed by a single-layer LSTM with 256 hidden units. The LSTM outputs are aggregated by temporal mean pooling, followed by dropout with $p=0.5$ \cite{srivastava2014dropout} and a fully connected classification layer that produces logits over the $K$ classes.

\subsubsection{Training}
Training follows a two-stage transfer-learning strategy. In Stage~1 the ResNet-18 backbone is frozen and only the LSTM and classifier are trained, so that the randomly initialized recurrent layers adapt to the fixed ImageNet features without disturbing them. In Stage~2 the entire network is fine-tuned end to end with a smaller learning rate. Both stages use the AdamW optimizer \cite{loshchilov2019adamw} and the cross-entropy loss, and the checkpoint with the highest validation accuracy is retained for testing. Performance is reported as validation accuracy, test accuracy, precision, recall, macro F1-score, and confusion matrices.

\subsubsection{Ablations}
\label{sec:ablations}
To understand which design choices matter, three additional \cnnlstm{} variants were evaluated:
\begin{itemize}
    \item \textbf{Attention \cnnlstm{}:} replaces temporal mean pooling with a learned additive attention mechanism \cite{bahdanau2015attention} that assigns a weight to each LSTM output before aggregation, allowing the model to emphasize the most informative time steps of the sign.
    \item \textbf{LayerNorm + Partial Fine-tuning:} applies layer normalization \cite{ba2016layernorm} to the LSTM outputs and, in Stage~2, unfreezes only the final residual block of ResNet-18 rather than the whole backbone, reducing the number of trainable parameters.
    \item \textbf{Matched LSTM:} reduces the capacity of the recurrent model so that it more closely matches the complexity of the landmark-based LSTM of Approach~2, isolating the contribution of the input representation from that of model size.
\end{itemize}
All variants use the same dataset splits, preprocessing, optimizer, and evaluation metrics as the baseline, so that differences in Table~\ref{tab:cnn_variants} can be attributed to the architectural change alone.

\subsection{Approach 2: \mplstm{}}
\label{sec:mplstm}

\subsubsection{Architecture}
Approach~2 is a landmark-based sequence classifier whose input is the fixed-length $32\times126$ landmark tensor of Equation~\eqref{eq:features}. As shown in Figure~\ref{fig:mediapipe_architecture}, each frame's 126-dimensional vector is first transformed by two frame-wise dense layers with 256 and 128 units, each followed by layer normalization \cite{ba2016layernorm}, a ReLU activation, and dropout \cite{srivastava2014dropout}. The resulting frame-level features are passed to an LSTM with 128 hidden units \cite{hochreiter1997lstm}, which models temporal dependencies across the 32-frame sequence. A 64-unit dense layer with additional dropout precedes the final softmax classifier over the $K$ classes. Frames in which no hand was detected are explicitly masked, so that zero-filled inputs do not contribute to the recurrent computation and cannot bias the learned temporal dynamics.

\subsubsection{Training}
The model is trained with fully supervised learning on the labeled MS-ASL classes. For both the five- and ten-class experiments, the official MS-ASL training, validation, and test splits are retained after preprocessing and landmark-quality filtering, so that no clip changes split membership. Training uses the Adam optimizer \cite{kingma2015adam} with an initial learning rate of $1\times10^{-3}$, the sparse categorical cross-entropy loss, a batch size of 8, and a maximum of 75 epochs. Balanced class weights, inversely proportional to class frequency, are applied in the loss to reduce the effect of class imbalance. Early stopping monitors the validation loss with a patience of 10 epochs and restores the best weights; a \texttt{ReduceLROnPlateau} scheduler halves the learning rate after four epochs without improvement, down to a minimum of $1\times10^{-6}$; and a \texttt{ModelCheckpoint} callback saves the model with the lowest validation loss. Performance is evaluated using accuracy, balanced accuracy, precision, recall, macro F1-score, loss curves, and confusion matrices.

\subsection{Evaluation Protocol}
\label{sec:evaluation}
Both pipelines are evaluated on the held-out MS-ASL test split of their respective processed datasets. In addition to overall accuracy, we report the macro-averaged F1-score, which weights every class equally and is therefore insensitive to the class imbalance in Table~\ref{tab:dataset10}, and, for the \mplstm{}, the balanced accuracy \cite{brodersen2010balanced}, defined as the mean per-class recall:
\begin{equation}
\label{eq:balacc}
\mathrm{BA} = \frac{1}{K}\sum_{k=1}^{K}\frac{\mathrm{TP}_k}{\mathrm{TP}_k+\mathrm{FN}_k}.
\end{equation}
Two reference points contextualize the ten-class results: a uniform random classifier achieves $1/K = 10.0\%$, and a majority-class classifier achieves the proportion of the most frequent test class. Table~\ref{tab:config} summarizes the configuration of the two approaches side by side.

Finally, to gauge real-time feasibility, both pipelines were run in a webcam-based streaming prototype, and the per-frame latency of the feature-extraction stage (ResNet-18 forward pass versus MediaPipe landmark extraction) and the end-to-end frame rate of the complete loop were measured.

\begin{table}[t]
\centering
\caption{Configuration of the two recognition pipelines.}
\label{tab:config}
\scriptsize
\setlength{\tabcolsep}{4pt}
\begin{tabular}{@{}>{\raggedright\arraybackslash}p{0.23\columnwidth}>{\raggedright\arraybackslash}p{0.35\columnwidth}>{\raggedright\arraybackslash}p{0.34\columnwidth}@{}}
\toprule
 & \textbf{\cnnlstm{}} & \textbf{\mplstm{}} \\
\midrule
Input per clip & $32\times224\times224\times3$ RGB frames & $32\times126$ hand landmarks \\
Frame encoder & Pretrained ResNet-18, 512-d output & Dense 256 $\rightarrow$ 128, LayerNorm, ReLU, dropout \\
Temporal model & LSTM, 256 hidden units & LSTM, 128 hidden units \\
Readout & Temporal mean pooling, dropout $p=0.5$ & Dense 64, dropout \\
Classifier & Fully connected + softmax & Softmax \\
Optimizer & AdamW, two-stage (frozen backbone, then full fine-tuning) & Adam, LR $10^{-3}$, halved on plateau (min $10^{-6}$) \\
Loss & Cross-entropy & Sparse categorical cross-entropy, balanced class weights \\
Batch / epochs & --- & 8 / up to 75, early stopping (patience 10) \\
Augmentation & Random brightness and contrast & --- \\
Imbalance handling & \texttt{WeightedRandomSampler} & Balanced class weights \\
Model selection & Highest validation accuracy & Lowest validation loss \\
Missing data & --- & Zero-filled and masked frames \\
\bottomrule
\end{tabular}
\end{table}

% ==================================================================
\section{Results}
\label{sec:results}

\subsection{Five-Class Experiments}
\label{sec:results5}
\begin{figure*}[t]
    \centering
    \begin{subfigure}[t]{0.35\textwidth}
        \centering
        \includegraphics[width=\linewidth]{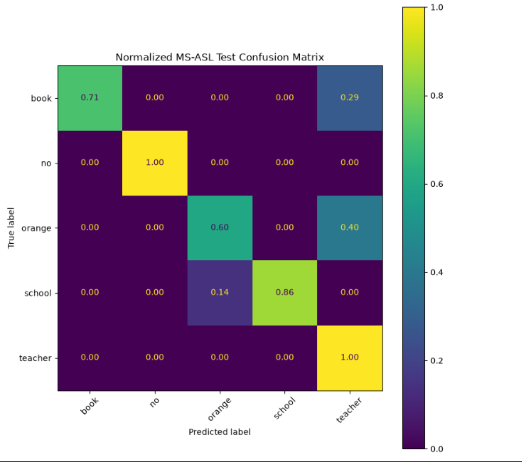}
        \Description{Five-by-five normalized confusion matrix for the CNN--LSTM on the five-class test set.}
        \caption{\cnnlstm{} (85.71\% test accuracy).}
        \label{fig:cnn5_cm}
    \end{subfigure}\hfill
    \begin{subfigure}[t]{0.35\textwidth}
        \centering
        \includegraphics[width=\linewidth]{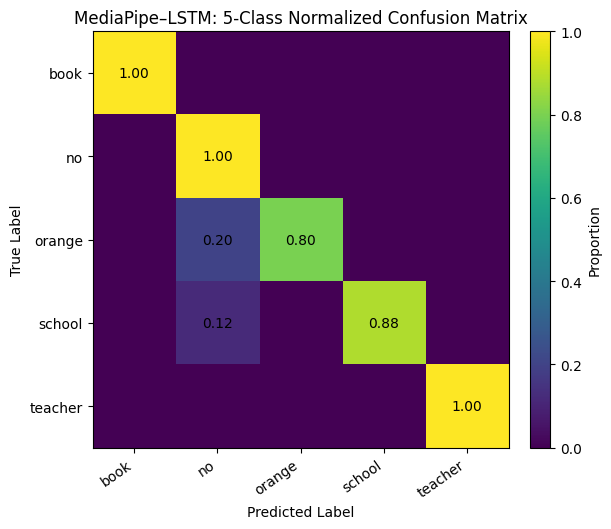}
        \Description{Five-by-five normalized confusion matrix for the MediaPipe--LSTM on the five-class test set.}
        \caption{\mplstm{} (94.6\% test accuracy).}
        \label{fig:mp5_cm}
    \end{subfigure}
    \caption{Row-normalized confusion matrices on the respective five-class MS-ASL test sets. Rows are true labels and columns are predictions. Both models recognize \sign{no} perfectly. The \cnnlstm{} achieves 85.71\% test accuracy, while the \mplstm{} achieves 94.6\%. For the \mplstm{}, \sign{book}, \sign{no}, and \sign{teacher} are recognized perfectly, and the only errors are one \sign{orange} clip and one \sign{school} clip, both misclassified as \sign{no}.}
    \label{fig:cm5}
\end{figure*}

The five-class subset (\sign{book}, \sign{no}, \sign{orange}, \sign{school}, \sign{teacher}) served as a proof of concept for both pipelines. Figure~\ref{fig:cm5} shows the normalized test confusion matrices of the two models side by side.

\subsubsection{\cnnlstm{}}
The five-class \cnnlstm{} achieved 87.18\% validation accuracy and 85.71\% test accuracy, with a test macro F1-score of 84.83\%, correctly classifying 30 of the 35 test videos. The confusion matrix in Figure~\ref{fig:cnn5_cm} shows that \sign{no} and \sign{teacher} were recognized with perfect recall. \sign{School} was recognized in 86\% of cases, with the remainder predicted as \sign{orange}, and \sign{book} in 71\% of cases, with the remainder predicted as \sign{teacher}. \sign{Orange} produced the lowest per-class F1-score: only 60\% of its test clips were recognized, and the remaining 40\% were labeled \sign{teacher}. The small gap between validation and test accuracy (87.18\% versus 85.71\%) indicates reasonable generalization within this limited five-class setting.

\subsubsection{\mplstm{}}
For five classes, the \mplstm{} achieved 94.6\% test accuracy and a macro F1-score of 0.942. As Figure~\ref{fig:mp5_cm} shows, performance was strong across all five classes. \sign{Book}, \sign{no}, and \sign{teacher} were recognized perfectly, while \sign{school} was recognized in 88\% of cases and \sign{orange} in 80\%. The only errors were one \sign{school} clip and one \sign{orange} clip, both misclassified as \sign{no}. These results indicate that hand-landmark sequences capture sufficient spatial and temporal information to distinguish the five signs in this smaller subset, although the lower recall for \sign{orange} and \sign{school} suggests that some signs remain more difficult to separate using hand landmarks alone.

\subsection{Ten-Class Dataset Yield}
\label{sec:results_yield}
Scaling to ten classes exposed the practical cost of working from MS-ASL metadata rather than distributed video. Table~\ref{tab:dataset10} lists the clips that survived preprocessing for each pipeline. The \cnnlstm{} preprocessing, which discards only clips whose videos could not be downloaded, retained 439 clips (283/83/73). The \mplstm{} preprocessing, which additionally discards clips outside the 0.8--6.0\,s window, clips from which 32 frames could not be sampled, and clips with a hand detected in fewer than 10 sampled frames, retained 388 clips (244/76/68); its stricter filters removed 51 further clips (11.6\% of the \cnnlstm{} set), with the largest losses for \sign{book} (40 versus 32) and \sign{deaf} (43 versus 35). Official split membership was retained in both cases; note that the official annotations allocate \sign{happy} an unusually large share of validation and test clips (13 and 9, against 21 training clips).

\begin{table}[t]
\centering
\caption{Ten-class dataset composition after preprocessing for each pipeline, and the mean MediaPipe hand-detection rate (Equation~\eqref{eq:detrate}) per class.}
\label{tab:dataset10}
\scriptsize
\setlength{\tabcolsep}{3.2pt}
\begin{tabular}{@{}lrrrrrrrrrc@{}}
\toprule
 & \multicolumn{4}{c}{\textbf{\cnnlstm{}}} & \multicolumn{4}{c}{\textbf{\mplstm{}}} & \\
\cmidrule(lr){2-5}\cmidrule(lr){6-9}
\textbf{Sign} & Train & Val. & Test & Total & Train & Val. & Test & Total & \makecell{Det.\\rate} \\
\midrule
book    & 26 &  7 & 7 & 40 & 19 &  7 & 6 & 32 & 0.78 \\
deaf    & 30 &  7 & 6 & 43 & 23 &  7 & 5 & 35 & 0.81 \\
doctor  & 28 &  6 & 7 & 41 & 28 &  4 & 7 & 39 & 0.86 \\
happy   & 21 & 13 & 9 & 43 & 21 & 13 & 9 & 43 & 0.84 \\
learn   & 28 &  7 & 7 & 42 & 25 &  6 & 7 & 38 & 0.82 \\
no      & 29 & 10 & 7 & 46 & 23 &  9 & 7 & 39 & 0.84 \\
school  & 33 &  7 & 7 & 47 & 28 &  7 & 6 & 41 & 0.77 \\
sit     & 26 & 10 & 7 & 43 & 23 &  9 & 6 & 38 & 0.79 \\
teacher & 33 &  8 & 9 & 50 & 29 &  7 & 8 & 44 & 0.68 \\
tired   & 29 &  8 & 7 & 44 & 25 &  7 & 7 & 39 & 0.75 \\
\midrule
\textbf{Total} & 283 & 83 & 73 & 439 & 244 & 76 & 68 & 388 & 0.80 \\
\bottomrule
\end{tabular}
\end{table}

\begin{figure}[t]
    \centering
    \includegraphics[width=\linewidth]{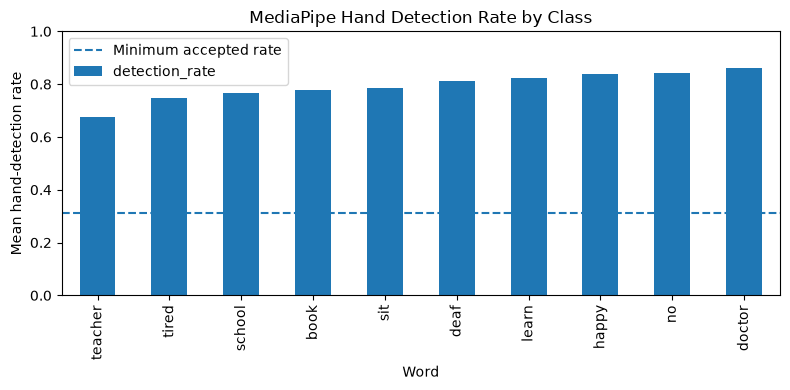}
    \Description{Bar chart of mean MediaPipe hand-detection rate for each of the ten signs, sorted from teacher at 0.68 to doctor at 0.86, with a dashed line at the minimum accepted rate of about 0.31.}
    \caption{Mean MediaPipe hand-detection rate per sign (fraction of the 32 sampled frames with at least one detected hand), sorted in increasing order. The dashed line marks the minimum accepted clip-level rate of $10/32\approx0.31$. All classes exceed the threshold by a wide margin, while \sign{teacher} and \sign{tired} show the lowest detection reliability.}
    \label{fig:mp_detection}
\end{figure}

Figure~\ref{fig:mp_detection} plots the mean hand-detection rate per class from the MediaPipe pipeline. Hand landmarks were detected in approximately 80\% of sampled frames on average, with class-level means ranging from 0.68 (\sign{teacher}) to 0.86 (\sign{doctor}). Every class lies comfortably above the minimum accepted rate of $10/32\approx0.31$ (dashed line), so the quality filter removed only individual low-coverage clips rather than entire classes. The three classes with the lowest coverage---\sign{teacher} (0.68), \sign{tired} (0.75), and \sign{school} (0.77)---are signs in which the hands move close to the face or torso, where partial occlusion, skin-toned backgrounds, and motion blur plausibly make per-frame hand detection less reliable.

\subsection{Ten-Class \cnnlstm{}}
\label{sec:results_cnn10}
The baseline \cnnlstm{} achieved 74.70\% validation accuracy, 60.27\% test accuracy (44 of 73 test clips), and a test macro F1-score of 60.90\% on the ten-class task. Table~\ref{tab:cnn_variants} places the baseline alongside the three ablations for both the five- and ten-class settings.

\begin{table}[t]
\centering
\caption{\cnnlstm{} baseline and ablation results on the five- and ten-class MS-ASL subsets. All variants share the same splits, preprocessing, optimizer, and metrics.}
\label{tab:cnn_variants}
\scriptsize
\setlength{\tabcolsep}{2.5pt}
\begin{tabular}{@{}>{\raggedright\arraybackslash}p{0.40\columnwidth}ccccc@{}}
\toprule
\textbf{Experiment} & \textbf{Classes} & \makecell{\textbf{Val.}\\\textbf{acc.}} & \makecell{\textbf{Test}\\\textbf{acc.}} & \makecell{\textbf{Test}\\\textbf{macro F1}} \\
\midrule
Baseline \cnnlstm{}                     &  5 & 87.18\% & \textbf{85.71\%} & 84.83\% \\
Baseline \cnnlstm{}                     & 10 & 74.70\% & \textbf{60.27\%} & \textbf{60.90\%} \\
\addlinespace
\cnnlstm{} + Attention                  &  5 & 76.92\% & \textbf{85.71\%} & \textbf{84.94\%} \\
\cnnlstm{} + Attention                  & 10 & 63.86\% & 52.05\% & 47.20\% \\
\addlinespace
\cnnlstm{} + LayerNorm + Partial fine-tuning &  5 & 64.10\% & 62.86\% & 54.74\% \\
\cnnlstm{} + LayerNorm + Partial fine-tuning & 10 & 49.40\% & 42.47\% & 39.91\% \\
\addlinespace
Matched LSTM architecture               &  5 & 41.03\% & 34.29\% & 28.67\% \\
Matched LSTM architecture               & 10 & 18.07\% &  8.22\% &  4.76\% \\
\bottomrule
\end{tabular}
\end{table}

Two observations follow from Table~\ref{tab:cnn_variants}. First, moving from five to ten classes reduced the baseline's test accuracy by more than 25 percentage points (85.71\% to 60.27\%), and the gap between validation and test accuracy widened from 1.5 to 14.4 points, signaling that the model's capacity to generalize was strained by the larger label space and the small number of training clips per class (21--33). Second, none of the ablations improved on the baseline in the ten-class setting. Attention pooling matched the baseline's five-class test accuracy (85.71\%) with a marginally higher macro F1 (84.94\% versus 84.83\%) but lower validation accuracy (76.92\%), and it fell to 52.05\% test accuracy on ten classes. Layer normalization combined with partial fine-tuning reduced accuracy in both settings (62.86\% and 42.47\%), indicating that restricting fine-tuning to the final residual block leaves too little of the backbone free to adapt from ImageNet to signing video. The capacity-matched LSTM collapsed to 34.29\% on five classes and 8.22\% on ten classes---below the 10\% chance level---showing that 512-dimensional ResNet features require substantially more recurrent capacity than 126-dimensional landmark features to be modeled effectively.

\begin{figure*}[t]
    \centering
    \begin{subfigure}[t]{0.36\textwidth}
        \centering
        \includegraphics[width=\linewidth]{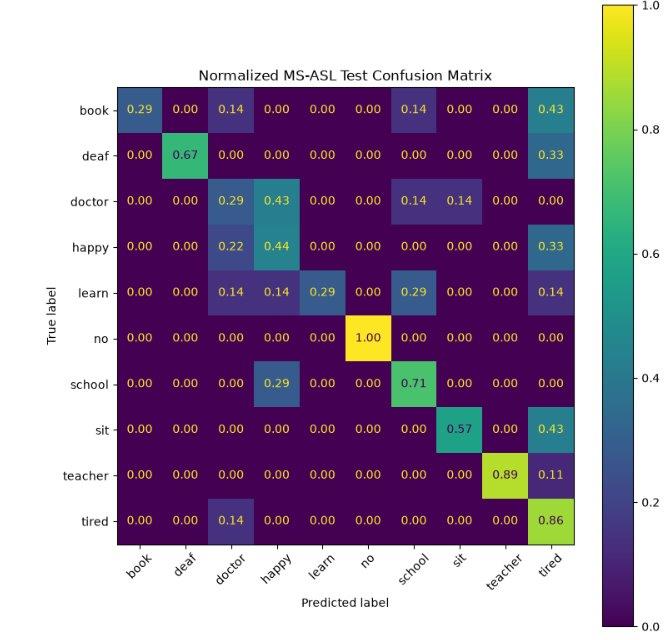}
        \Description{Ten-by-ten normalized confusion matrix for the CNN--LSTM on the ten-class test set.}
        \caption{\cnnlstm{} (60.27\% test accuracy, 73 clips).}
        \label{fig:cnn10_cm}
    \end{subfigure}\hfill
    \begin{subfigure}[t]{0.36\textwidth}
        \centering
        \includegraphics[width=\linewidth]{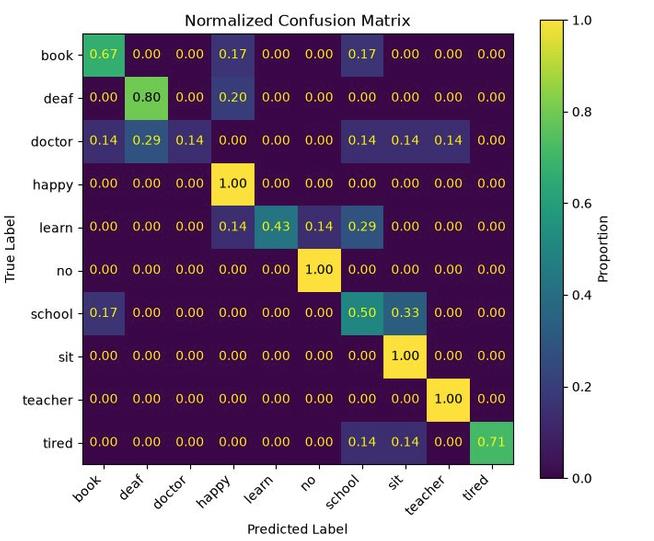}
        \Description{Ten-by-ten normalized confusion matrix for the MediaPipe--LSTM on the ten-class test set.}
        \caption{\mplstm{} (73.5\% test accuracy, 68 clips).}
        \label{fig:mp10_cm}
    \end{subfigure}
    \caption{Row-normalized confusion matrices on the ten-class MS-ASL test sets (73 versus 68 clips, because the pipelines apply different quality filters). Both models recognize \sign{no} perfectly; the \cnnlstm{} systematically over-predicts \sign{tired}, whereas the \mplstm{}'s errors concentrate on \sign{doctor}, \sign{learn}, and \sign{school}.}
    \label{fig:cm10}
\end{figure*}

The normalized confusion matrix in Figure~\ref{fig:cnn10_cm} reveals a strongly non-uniform error pattern. \sign{No} (100\%), \sign{teacher} (89\%), and \sign{tired} (86\%) were recognized reliably, and \sign{school} (71\%) reasonably well. The remaining classes were recognized in at most two-thirds of cases (\sign{deaf} 67\%, \sign{sit} 57\%), with \sign{happy} at 44\% and \sign{book}, \sign{doctor}, and \sign{learn} each at only 29\%. The dominant failure mode is a bias toward \sign{tired}: 43\% of \sign{book} clips, 43\% of \sign{sit} clips, 33\% of \sign{deaf} clips, 33\% of \sign{happy} clips, 14\% of \sign{learn} clips, and 11\% of \sign{teacher} clips were predicted as \sign{tired}. A second cluster of confusion links \sign{doctor}, \sign{happy}, and \sign{school}, with 43\% of \sign{doctor} and 29\% of \sign{school} clips predicted as \sign{happy}. All three of these signs involve one hand making contact with the other hand or the upper body, and the appearance-based model appears to key on this coarse motion rather than on the finer hand shape that distinguishes them.

\begin{figure*}[t]
    \centering
    \begin{subfigure}[t]{0.37\textwidth}
        \centering
        \includegraphics[width=\linewidth]{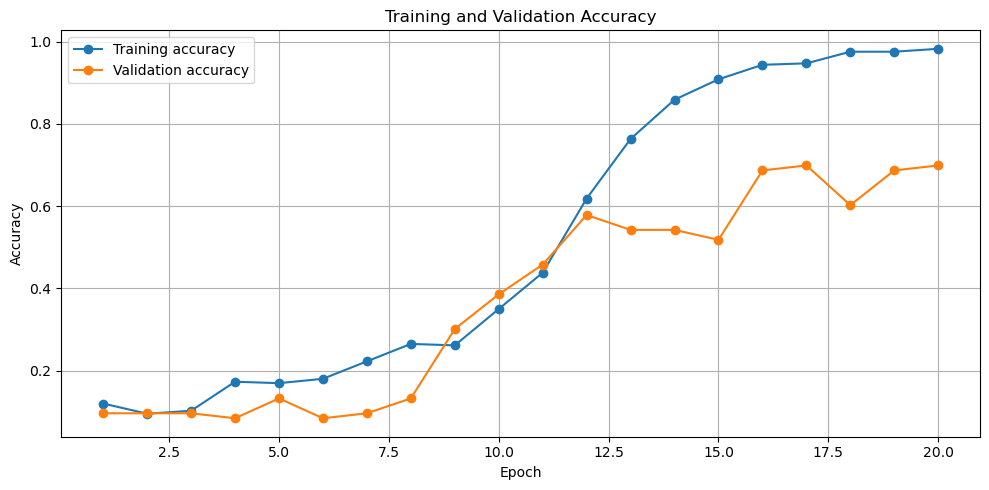}
        \Description{Line plot of CNN--LSTM training and validation accuracy over 20 epochs.}
        \caption{\cnnlstm{}.}
        \label{fig:cnn10_training}
    \end{subfigure}\hfill
    \begin{subfigure}[t]{0.37\textwidth}
        \centering
        \includegraphics[width=\linewidth]{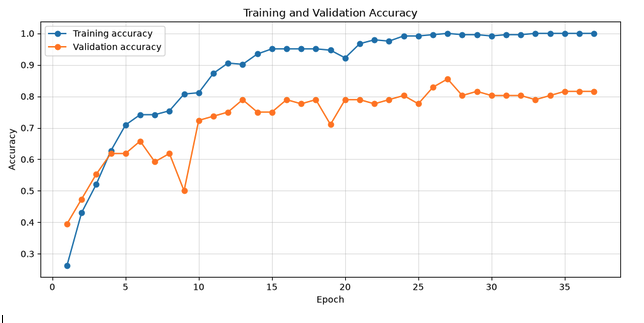}
        \Description{Line plot of MediaPipe--LSTM training and validation accuracy over approximately 37 epochs.}
        \caption{\mplstm{}.}
        \label{fig:mp10_training}
    \end{subfigure}
    \caption{Training and validation accuracy per epoch on the ten-class task. (a)~The \cnnlstm{} stays near chance for eight epochs, then rises sharply to about 0.98 training accuracy by epoch 20 while validation accuracy plateaus near 0.70. (b)~The \mplstm{} reaches 1.0 training accuracy by about epoch 25 while validation accuracy plateaus near 0.82 until early stopping after roughly 37 epochs. Both show a persistent train--validation gap indicative of overfitting.}
    \label{fig:training}
\end{figure*}

Figure~\ref{fig:cnn10_training} shows the accuracy curves over 20 training epochs. Both training and validation accuracy remain close to the 10\% chance level for the first eight epochs, after which training accuracy rises steeply from about 0.26 at epoch~9 to 0.98 at epoch~20. Validation accuracy follows with a lag, climbing to roughly 0.58 by epoch~12 and then fluctuating between approximately 0.52 and 0.70 for the rest of training. The widening gap between the two curves after epoch~12 is a clear sign of overfitting to the 283 training clips, and it is consistent with the 14.4-point validation--test gap reported above.

\subsection{Ten-Class \mplstm{}}
\label{sec:results_mp10}
The \mplstm{} achieved 73.5\% test accuracy (50 of 68 clips), 72.5\% balanced accuracy (Equation~\eqref{eq:balacc}), and a test loss of 1.107 on the ten-class task. This corresponds to roughly 7.4 times the uniform random baseline of 10.0\% and is well above the majority-class baseline of 13.2\% (the share of \sign{happy}, the most frequent test class, with 9 of 68 clips). The close agreement between accuracy and balanced accuracy indicates that the result is not driven by the more frequent classes.

\begin{table}[t]
\centering
\caption{Per-class \mplstm{} precision, recall, and F1-score on the held-out ten-class test set (68 clips). The macro-averaged recall equals the balanced accuracy of 72.5\%.}
\label{tab:mp10_classification}
\small
\setlength{\tabcolsep}{5pt}
\begin{tabular}{@{}lrrrr@{}}
\toprule
\textbf{Sign} & \textbf{Precision} & \textbf{Recall} & \textbf{F1} & \textbf{Support} \\
\midrule
book    & 0.67 & 0.67 & 0.67 & 6 \\
deaf    & 0.67 & 0.80 & 0.73 & 5 \\
doctor  & 1.00 & 0.14 & 0.25 & 7 \\
happy   & 0.75 & 1.00 & 0.86 & 9 \\
learn   & 1.00 & 0.43 & 0.60 & 7 \\
no      & 0.88 & 1.00 & 0.93 & 7 \\
school  & 0.38 & 0.50 & 0.43 & 6 \\
sit     & 0.60 & 1.00 & 0.75 & 6 \\
teacher & 0.89 & 1.00 & 0.94 & 8 \\
tired   & 1.00 & 0.71 & 0.83 & 7 \\
\midrule
\textbf{Macro average} & 0.78 & 0.73 & 0.70 & 68 \\
\bottomrule
\end{tabular}
\end{table}

Table~\ref{tab:mp10_classification} breaks the result down by class, and Figure~\ref{fig:mp10_cm} shows the corresponding confusion matrix. Four classes---\sign{happy}, \sign{no}, \sign{sit}, and \sign{teacher}---were recognized with perfect recall, and \sign{teacher} (F1 $=0.94$) and \sign{no} (F1 $=0.93$) combine this with high precision. \sign{Tired} (F1 $=0.83$) and \sign{deaf} (F1 $=0.73$) were also handled well. The weakest classes are \sign{doctor} and \sign{school}. \sign{Doctor} was recognized in only 1 of 7 test clips (recall 0.14) even though the model's predictions of \sign{doctor} were always correct (precision 1.00): its clips were scattered across \sign{deaf} (29\%) and \sign{book}, \sign{school}, \sign{sit}, and \sign{teacher} (14\% each). \sign{School} suffered from both low recall (0.50) and low precision (0.38), receiving spurious predictions from \sign{learn} (29\%), \sign{book}, \sign{doctor}, and \sign{tired}, while a third of its own clips were labeled \sign{sit}. \sign{Learn} likewise had perfect precision but only 0.43 recall. The overall pattern is that the landmark model rarely makes false-positive errors on distinctive signs but under-recognizes signs whose hand configurations resemble those of other classes in the subset.

The training curves in Figure~\ref{fig:mp10_training} show fast initial progress: validation accuracy reaches about 0.72 by epoch~10 and 0.79 by epoch~13, while training accuracy passes 0.9 by epoch~12. Training accuracy saturates at 1.0 from roughly epoch~25 onward, whereas validation accuracy peaks near 0.85 around epoch~27 and otherwise plateaus at approximately 0.82. Training terminated after roughly 37 epochs, well before the 75-epoch cap, as early stopping engaged on the validation loss. The plateau, together with the lower test accuracy of 73.5\%, indicates that the model overfits the 244 training sequences despite dropout, layer normalization, and class weighting.

\subsection{Cross-Approach Summary and Real-Time Latency}
\label{sec:results_summary}
Table~\ref{tab:summary} consolidates the headline results of the two approaches. On the five-class task, the \mplstm{} achieved 94.6\% test accuracy compared with 85.71\% for the \cnnlstm{}, a difference of approximately 8.9 percentage points. On the ten-class task, the \mplstm{} achieved 73.5\% test accuracy compared with 60.27\% for the \cnnlstm{}, a difference of 13.2 percentage points, and a macro F1-score of 0.70 compared with 0.609. As emphasized throughout, however, the two models were evaluated on differently filtered ten-class test sets of 68 and 73 clips, respectively, so these cross-approach comparisons should be interpreted with caution.

\begin{table}[t]
\centering
\caption{Summary of the two approaches. Accuracy and macro F1 are on the respective held-out test sets. Latency figures are per-frame feature-extraction times measured in the webcam prototype; both pipelines streamed at a similar end-to-end rate.}
\label{tab:summary}
\footnotesize
\setlength{\tabcolsep}{4pt}
\begin{tabular}{@{}lcc@{}}
\toprule
 & \textbf{\cnnlstm{}} & \textbf{\mplstm{}} \\
\midrule
Input representation & RGB frames & Hand landmarks \\
Per-frame feature dimension & 512 & 126 \\
Five-class test accuracy & 85.71\% & 94.6\% \\
Five-class test macro F1 & 0.848 & 0.942 \\
Ten-class usable / test clips & 439 / 73 & 388 / 68 \\
Ten-class test accuracy & 60.27\% & 73.5\% \\
Ten-class test macro F1 & 0.609 & 0.70 \\
Ten-class balanced accuracy & --- & 72.5\% \\
Feature-extraction latency (per frame) & $\approx$70--80\,ms or more & $\approx$30--40\,ms \\
End-to-end streaming rate & $\approx$7--8 FPS & $\approx$7--8 FPS \\
\bottomrule
\end{tabular}
\end{table}

The webcam prototype confirmed an efficiency advantage for the landmark pipeline at the feature-extraction stage: MediaPipe landmark extraction generally required approximately 30--40\,ms per frame, whereas the ResNet-18 feature extractor required approximately 70--80\,ms or more per frame. Despite this roughly two-fold difference, both pipelines achieved a similar overall streaming rate of approximately 7--8 frames per second, indicating that frame capture, buffering, and interface overhead, rather than feature extraction alone, bounded end-to-end throughput.

% ==================================================================
\section{Discussion}
\label{sec:discussion}

\subsection{Appearance-Based Versus Landmark-Based Representations}
The results demonstrate that coupling a pretrained CNN with an LSTM is an effective recipe for isolated sign recognition from raw video, consistent with prior recurrent-convolutional work \cite{donahue2015lrcn,bantupalli2018asl}. The CNN supplies spatial features for each frame, the LSTM integrates them over time, and the two-stage transfer-learning schedule makes it possible to train on only a few hundred clips by reusing pretrained ImageNet features. The primary limitation of the \cnnlstm{} is precisely that data scarcity: many videos referenced by the filtered MS-ASL subset were unavailable, leaving 21--33 training clips per class, and the model confused signs with similar motion patterns in both the five- and ten-class experiments (Figures~\ref{fig:cnn5_cm} and~\ref{fig:cnn10_cm}).

A central result is that the landmark-based \mplstm{} recognized ten word-level ASL classes at 73.5\% test accuracy despite the variation in resolution, lighting, framing, and signing style across the source clips, and despite observing only 21 landmarks per hand; hand configuration and trajectory alone therefore carry substantial information for these signs. The landmark pipeline explicitly separates feature extraction from temporal modeling: MediaPipe converts each RGB frame into structured hand coordinates \cite{zhang2020mediapipe}, so the LSTM can concentrate on temporal motion rather than on low-level visual features \cite{hochreiter1997lstm}. Compared with the 512-dimensional features of a pretrained ResNet \cite{he2016resnet}, the 126-dimensional landmark features are more compact and more interpretable, since each coordinate corresponds to an anatomical hand location. Recent work reports similar success combining MediaPipe landmarks with LSTM temporal modeling for real-time sign recognition \cite{uddin2025norwegian,kamble2025slrnet}.

\subsection{What the Ablations Reveal}
The \cnnlstm{} ablations in Table~\ref{tab:cnn_variants} are informative even though none provided a consistent improvement over the baseline. The failure of the capacity-matched LSTM (8.22\% on ten classes, below chance) is the clearest evidence that the two representations place very different demands on the temporal model: a small recurrent network suffices for landmark trajectories, which are already semantically structured, but cannot extract sign-discriminative dynamics from high-dimensional, appearance-laden CNN features. Attention pooling \cite{bahdanau2015attention} did not help; with roughly 280 training clips, the additional attention parameters appear to add variance rather than useful selectivity, and its lower validation accuracy (63.86\% versus 74.70\%) suggests a less stable optimization. Finally, restricting fine-tuning to the last residual block, even with layer normalization \cite{ba2016layernorm}, underperformed full fine-tuning by a wide margin (42.47\% versus 60.27\%), indicating that the domain shift from ImageNet photographs to signing video is large enough that most of the backbone benefits from adaptation. These findings argue for keeping the temporal model reasonably wide and fine-tuning the entire encoder when training an appearance-based model on small sign datasets.

\subsection{Class-Level Error Analysis}
Class-level results illustrate the trade-off introduced by the simplified landmark representation. \sign{Teacher}, \sign{happy}, and \sign{no} achieved strong precision and recall with the \mplstm{} (Table~\ref{tab:mp10_classification}), suggesting that signs with distinctive hand configurations or trajectories are represented effectively by hand landmarks alone. In contrast, \sign{doctor} and \sign{school} were substantially harder, plausibly because they depend on subtle wrist orientation, overlapping hand configurations, or the position of the hands relative to the head and body. A landmark-only representation discards contextual information---facial expression, body posture, hand appearance, and surrounding visual cues---that the \cnnlstm{} can in principle retain; similar confusion between gestures with overlapping landmark patterns has been reported in landmark-based recognition work \cite{uddin2025norwegian}.

The two models also fail differently. The \cnnlstm{}'s errors are dominated by a bias toward \sign{tired}, which attracted misclassified clips from six other signs (Figure~\ref{fig:cnn10_cm}), a pattern characteristic of an appearance model that has latched onto coarse motion or background statistics shared across clips. The \mplstm{}'s errors instead concentrate on a few low-recall classes whose predictions remain precise (\sign{doctor} and \sign{learn} both have precision 1.00), which points to genuine ambiguity in the landmark trajectories rather than a global bias. Notably, the lower detection rates for \sign{teacher} (0.68) and \sign{tired} (0.75) in Figure~\ref{fig:mp_detection} did not translate into lower accuracy, indicating that the 10-frame minimum and the masking of undetected frames made the model robust to moderate landmark drop-out.

\subsection{Efficiency and Real-Time Feasibility}
The webcam experiment showed a clear efficiency advantage for MediaPipe at the feature-extraction stage (approximately 30--40\,ms per frame versus 70--80\,ms or more for the CNN), yet both pipelines streamed at approximately 7--8 FPS. Frame buffering, webcam capture, and interface overhead evidently consume a large share of the per-frame budget and must be optimized before either model can exploit its full speed. The landmark model additionally offers a far smaller input footprint (126 versus $224\times224\times3$ values per frame) and a smaller downstream network, which favors deployment on resource-constrained devices, in line with the on-device design goals of MediaPipe \cite{zhang2020mediapipe,lugaresi2019mediapipe}.

\subsection{Limitations and Threats to Validity}
\label{sec:limitations}
Several limitations qualify these conclusions. First and most important, the accuracy difference between the \cnnlstm{} and the \mplstm{} should be interpreted cautiously because the two pipelines used different preprocessing and quality filters and were therefore trained and tested on different clip sets (439 versus 388 clips; 73 versus 68 test clips); the landmark-quality filter removes exactly those clips in which hands are hard to see, which may make the \mplstm{} test set easier. A shared clip manifest should be created before training so that both models are evaluated on precisely the same videos. Second, the test sets are small---5 to 9 clips per class---so each per-class value in Table~\ref{tab:mp10_classification} and Figure~\ref{fig:cm10} rests on a handful of clips, and one or two clips shift per-class metrics by 10--20 points. Third, each configuration was trained once, so run-to-run variance was not quantified. Fourth, the landmark audit measures coverage, not coordinate accuracy, because MS-ASL provides no keypoint ground truth. Finally, the latency figures come from an informal prototype; model size, memory usage, extraction latency, and throughput should be benchmarked systematically with repeated trials on consistent hardware.

\subsection{Future Work}
Future work could investigate hybrid architectures that fuse landmark-based representations with RGB visual features, so that the interpretability and efficiency of landmarks are retained while the contextual cues needed for signs such as \sign{doctor} and \sign{school} are recovered. Additional motion descriptors derived from the landmarks---velocity, frame-to-frame displacement, and joint angles---may provide richer temporal information at negligible cost, echoing the value of low-cost handcrafted descriptors reported by Carneiro et al.\ \cite{carneiro2024sign}. Facial, mouth, and body-pose landmarks could supply complementary cues for signs with similar hand configurations \cite{uddin2025norwegian}. On the modeling side, Transformer-based temporal encoders \cite{vaswani2017attention} are a natural comparator to the LSTM, and stronger augmentation and regularization would directly target the overfitting visible in Figure~\ref{fig:training}. Larger signer-independent training sets, drawn for instance from the full MS-ASL vocabulary or from WLASL \cite{li2020wlasl}, more systematic hyperparameter tuning, and formal real-time deployment benchmarks would further improve generalizability and practical performance.

% ==================================================================
\section{Conclusion}
\label{sec:conclusion}
This study compared an RGB-based \cnnlstm{} pipeline with a landmark-based \mplstm{} pipeline for word-level ASL recognition from MS-ASL videos, from raw metadata to real-time prototypes. Both approaches performed well on five classes (85.71\% and 94.6\% test accuracy) and both degraded on ten classes (60.27\% and 73.5\%), with the landmark model retaining a larger share of its accuracy; \cnnlstm{} ablations showed that neither attention pooling nor partial fine-tuning improved on the baseline and that a capacity-matched recurrent model fails outright on CNN features. The \mplstm{} provided a compact, interpretable representation with roughly half the feature-extraction latency of the CNN encoder, whereas the \cnnlstm{} retained richer contextual visual information. Neither representation is universally superior: landmark models are efficient and effective for signs driven primarily by hand configuration and motion, while RGB models may be better suited to signs that require body-relative or appearance-based context. A controlled comparison using identical clip manifests, repeated training runs, and standardized deployment benchmarks is needed before stronger conclusions can be drawn, and hybrid models that combine the two representations are the most promising direction toward practical real-time sign-to-text systems.

% ==================================================================
\bibliographystyle{ACM-Reference-Format}
\bibliography{main}

\end{document}